\documentclass[letterpaper]{article}
\usepackage[preprint]{aaai2027}
\usepackage[hyphens]{url}
\usepackage{graphicx}
\usepackage{natbib}
\usepackage{caption}
\usepackage{booktabs}
\usepackage{multirow}
\usepackage{amsmath}
\usepackage{amssymb}
\usepackage{xcolor}
\usepackage{colortbl}

\title{PerturbAlign: Adaptive Multi-Reference Learning\\
       for Cell Perturbation Response Prediction with LLMs}

\author{%
  Jie Deng\textsuperscript{\normalfont 1,2},
  Dan Liu\textsuperscript{\normalfont 1,2},
  Libo Zhang\textsuperscript{\normalfont 1}\corresponding
}
\affiliations{%
  \textsuperscript{1}Institute of Software, Chinese Academy of Sciences\\
  \textsuperscript{2}University of Chinese Academy of Sciences\\
  dengjie242@mails.ucas.ac.cn, libo@iscas.ac.cn
}

\begin{document}
\maketitle

\begin{abstract}
Cell perturbation response prediction asks how gene expression changes after a
genetic or chemical intervention. LLM-based methods cast this task as
conditional gene-sequence generation, but destructive transcriptomic profiling
yields independently sampled control and perturbed populations without
observed cell-level counterfactual pairs. Fixing one randomly sampled,
condition-matched response for each control turns an arbitrary correspondence
into token-level supervision, introducing pairing bias.
We introduce PerturbAlign, a multi-reference learning framework for LLM-based
gene-sequence training on unpaired perturbation data. Dynamic Matching
adaptively updates supervised fine-tuning targets through confidence-gated
balanced matching, while a multi-reference reward evaluates each Group Relative
Policy Optimization (GRPO) rollout against multiple condition-matched
references. Across sci-Plex3 and LINCS L1000,
PerturbAlign improves Kendall correlation by $8.7$ percentage points and
reduces MMD by $0.074$ on average across out-of-distribution (OOD) evaluations
relative to Random-pairing SFT. Its multi-reference
reward also consistently outperforms its single-reference counterpart. By
preserving response multiplicity rather than fixing arbitrary cell-level
pairs, PerturbAlign aligns LLM supervision with the set-valued structure of
perturbation data.
\end{abstract}

% Optional anonymous links belong here, between the abstract and main body.
% \begin{links}
%   \link{Anonymous Code}{https://anonymous.4open.science/r/PROJECT}
% \end{links}

\section{Introduction}

Cell perturbation response prediction aims to model how gene expression changes
after a genetic or chemical intervention. Given the state of a control cell and
a perturbation condition, such as gene knockout, gene activation, or drug
treatment, the task is to predict the cell state observed after the
intervention. Such predictions can help identify gene functions and regulatory
relationships
\citep{dixit2016perturb,norman2019exploring,replogle2022mapping},
characterize how drugs affect cellular processes
\citep{subramanian2017next,ye2018drug,srivatsan2020massively}, compare
intervention effects across different cellular contexts, and support drug
screening, early-stage drug development, and therapeutic target identification
\citep{qi2024predicting}.

\begin{figure}[t]
  \centering
  \includegraphics[width=\columnwidth]{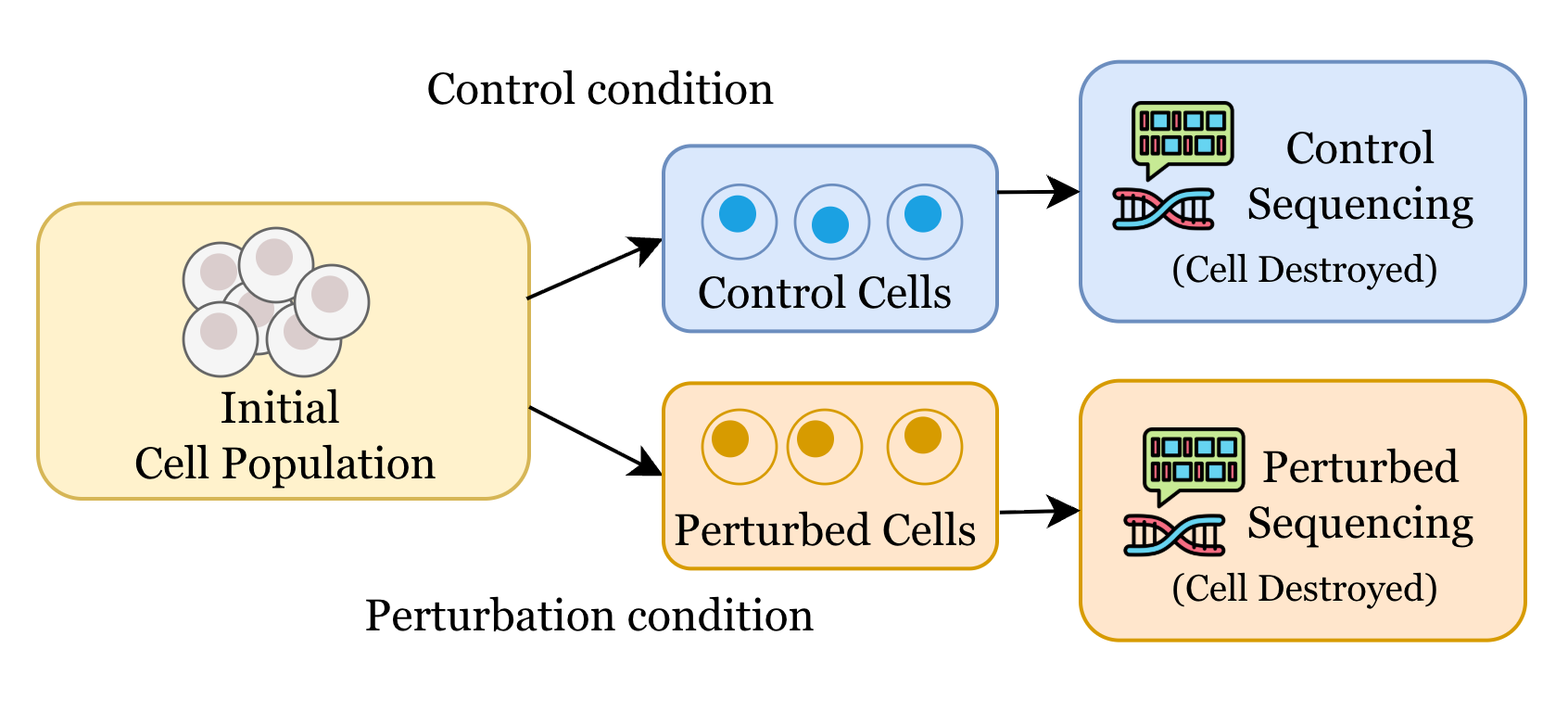}
  \caption{\textbf{Unpaired perturbation data.} Destructive transcriptomic
  profiling measures separate control and perturbed populations, so no
  cell-level correspondence is observed.}
  \label{fig:unpaired}
\end{figure}

A key characteristic of perturbation-response data is that control and
perturbed states are not observed as matched before-and-after pairs. Measuring
gene expression typically requires cell lysis, which destroys the measured
cells and prevents the same cells from being profiled both before and after an
intervention \citep{chen2022live, armbrust2026non}. Control and perturbed states are therefore collected from
separate samples or independently observed cell populations, as illustrated in
Figure~\ref{fig:unpaired}. Moreover, the same perturbation condition can produce
multiple different responses because of biological and experimental variation \citep{bunne2021learning, song2023decoding}.
The observed data thus provide sets of control and condition-matched response
states, but no experimentally established correspondence between individual
observations in the two sets.

Prior work has primarily learned perturbation effects from continuous
gene-expression profiles. Methods such as scGen
\citep{lotfollahi2019scgen} and CPA
\citep{lotfollahi2023predicting} use latent shifts or factorized
representations, while GEARS \citep{roohani2024predicting} incorporates
gene-interaction structure to predict post-perturbation expression. Other
methods address the unpaired structure more directly at the population level.
CellOT \citep{bunne2021learning} learns a transport map between control and
response distributions, while PerturbDiff \citep{yuan2026perturbdiff} models
perturbation responses through distribution-level generation.

More recently, LLM-based methods have represented cellular states as gene
sequences and formulated perturbation prediction as conditional generation.
Cell2Sentence (C2S) \citep{levine2024cell2sentence} serializes each cellular
state as a ranked gene sequence, and C2S-Scale
\citep{rizvi2025scaling} extends this formulation to larger models and
multi-stage training. CellDuality \citep{chen2026cellduality} further explores
forward and inverse prediction objectives, while SC-Arena
\citep{zhao2026sc} provides a unified evaluation framework for cellular
generation tasks. For perturbation prediction, C2S and C2S-Scale construct
sequence-level supervision by randomly pairing control and response
observations from the same condition, whereas SC-Arena evaluates generated
responses against a condition-level mean profile. Randomly fixing one response
introduces pairing bias, while averaging the response population discards
variation among the observed states.

Our key insight is simple: LLM training should \textbf{preserve each
condition-matched response set instead of committing to a single sequence
target.}

Based on this insight, we propose PerturbAlign. During SFT, Dynamic Matching
constructs concrete targets through balanced matching within a
condition-consistent response pool. Candidate assignments are scored using model
compatibility and perturbation-direction consistency, and a confidence gate
updates the default assignment only when the proposed matching is sufficiently
reliable. During GRPO, the multi-reference reward evaluates each generated
response against multiple responses observed under the same condition rather
than a single fixed reference. PerturbAlign therefore uses the same response set
in forms suited to token-level supervision and scalar reward optimization.

Across sci-Plex3 and LINCS OOD-cell and OOD-pert splits, SFT with Dynamic
Matching (Dynamic SFT) improves ordering, retrieval, and distributional metrics
over Random-pairing SFT. Multi-reference GRPO further improves Kendall
correlation and lowers MMD relative to its single-reference counterpart across
both datasets and OOD settings.

\paragraph{Contributions.}
\begin{itemize}
\setlength{\itemsep}{1pt}
\setlength{\parskip}{0pt}
\setlength{\parsep}{0pt}

\item We formulate set-valued supervision for LLM-based gene-sequence
perturbation prediction and identify the pairing bias and information loss
introduced by reducing condition-matched response sets to randomly fixed or
averaged sequence targets.

\item We introduce PerturbAlign, which retains multiple condition-matched
responses and constructs objective-specific supervision through Dynamic
Matching for SFT and a multi-reference reward for GRPO.

\item We evaluate PerturbAlign on sci-Plex3 and LINCS under OOD-cell and
OOD-pert splits, demonstrating improvements in ordering,
retrieval, and distributional fidelity. Controlled ablations and control-state
analyses further isolate the effects of the matching and reward components.
\end{itemize}

\section{Problem Setup}

\paragraph{Perturbation prediction as sequence generation.}
Let $\mathcal{V}$ be a gene vocabulary of size $V$ and
$\mathbf{z}\in\mathbb{R}_{+}^{V}$ a cell's expression profile. Following the
cell-sentence representation, we encode the cell as
$s_k(\mathbf{z})=(g_{\pi_1},\ldots,g_{\pi_k})$, where
$z_{\pi_1}\geq\cdots\geq z_{\pi_k}$ are the $k$ highest expression values.
A condition $c=(u,p)$ combines a cellular context $u$, instantiated primarily
as cell-line identity in our datasets, with a perturbation specification $p$
that includes intervention identity, dose, and exposure time when available.
The context $u$ defines the experimental setting, whereas $\mathbf{z}$ captures
the expression state of an individual cell. Given a control sentence
$x=s_k(\mathbf{z}^{\mathrm{ctrl}})$ and $c$, the task is to generate a perturbed
sentence $y=s_k(\mathbf{z}^{\mathrm{pert}})$ with
\begin{equation}
  \label{eq:sequence-generation}
  p_\theta(y\mid x,c)
  = \prod_{t=1}^{k}p_\theta(y_t\mid y_{<t},x,c).
\end{equation}

\paragraph{Unpaired response sets.}
Sequencing consumes the assayed cells, so the same cell cannot be observed both
before and after perturbation. For each condition $c$, we therefore observe an independently measured control set
$\mathcal{X}(c)=\{x_i\}_{i=1}^{N_c}$ and response set
$\mathcal{R}(c)=\{y_j\}_{j=1}^{M_c}$, with no correspondence between their
members. The observed training unit is therefore the pair of sets
$(\mathcal{X}(c),\mathcal{R}(c))$. Each $y_j$ is a response observation from the
appropriate condition-level population. Sequence training constructs targets
from these two independently observed sets.

\section{Method}

PerturbAlign addresses the supervision mismatch in LLM-based gene-sequence
perturbation prediction by treating condition-matched responses as a set. For
each condition $c$, the control set $\mathcal{X}(c)$ and response set
$\mathcal{R}(c)$ are independently sampled, so the data do not identify a
cell-level correspondence between a control and a response. Rather than fixing
an arbitrary matching, PerturbAlign preserves the response set and derives
learning signals from its condition-level structure. Dynamic Matching
constructs a balanced, model-adaptive matching within a small
condition-consistent matching pool (Section~\ref{sec:dm}); the multi-reference
reward evaluates each generated response against multiple observations from
$\mathcal{R}(c)$
(Section~\ref{sec:mr}). Together, the two components convert the same
set-valued observations into complementary training signals without discarding
the multiplicity of valid responses.

\subsection{Dynamic Matching}
\label{sec:dm}

\begin{figure*}[t]
  \centering
  \includegraphics[width=0.98\textwidth]{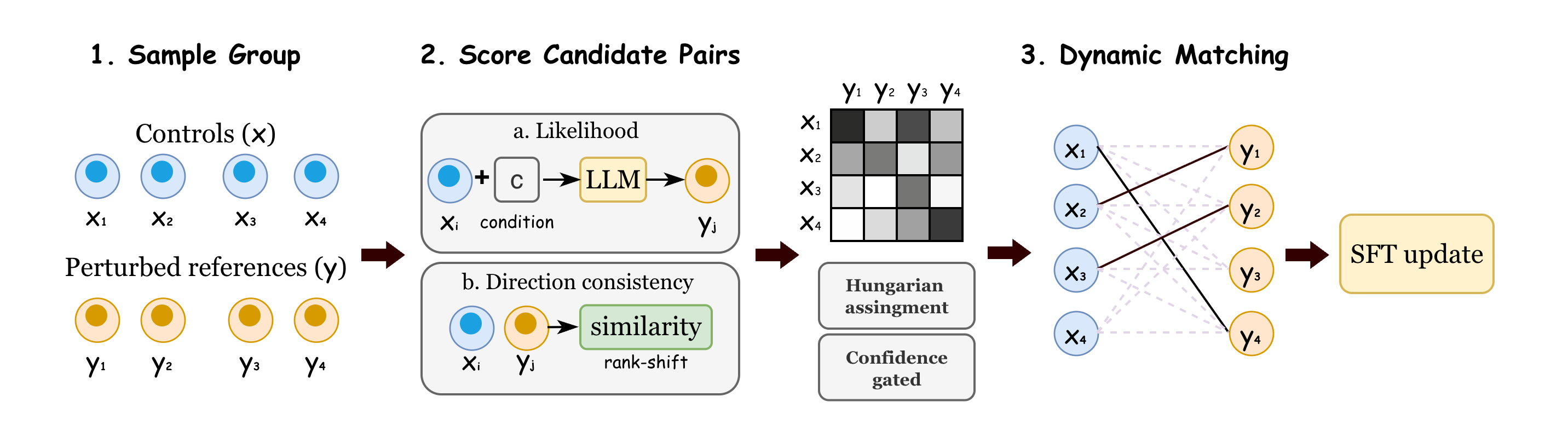}
  \caption{\textbf{Dynamic Matching.} From a condition-consistent matching pool
  of $B_{\mathrm{match}}$ controls (blue) and $B_{\mathrm{match}}$ observed
  responses (orange), every candidate match is scored by
  (a)~length-normalized model compatibility and
  (b)~perturbation-direction consistency. The composite compatibility scores
  form a $B_{\mathrm{match}}\times B_{\mathrm{match}}$ matrix, from which the Hungarian algorithm proposes a
  balanced one-to-one matching. A confidence gate adopts the proposal
  when its gain over the default matching meets a threshold; the selected
  matches then define the sequence-level training targets. Dashed lines show
  candidate matches and solid red lines show the selected matches.}
  \label{fig:matching}
\end{figure*}

In unpaired data, a control is compatible with a response set rather than with a
uniquely observed target. Random-pairing SFT nevertheless fixes one
sampled condition-matched response during data preparation and keeps that
matching throughout training. Dynamic Matching revisits this matching as the
model evolves: it scores all candidate matches in a condition-consistent matching
pool, proposes a balanced one-to-one matching, and changes the selected matches
only when the proposal is sufficiently reliable.

\paragraph{Condition-consistent matching pools.}
For a condition $c$ we sample a matching pool of $B_{\mathrm{match}}$ controls
$\{x_1,\dots,x_{B_{\mathrm{match}}}\}\subset\mathcal{X}(c)$ and
$B_{\mathrm{match}}$ responses
$\{y_1,\dots,y_{B_{\mathrm{match}}}\}\subset\mathcal{R}(c)$. All $2B_{\mathrm{match}}$ sentences
are real observations from the same condition. Restricting the matching to a
pool bounds its cost and ensures that every candidate response comes from the
same condition-consistent response set.

\paragraph{Model compatibility.}
For each candidate match $(x_i,y_j)$, the model compatibility score measures
whether the current generator regards $y_j$ as plausible under control $x_i$
and condition $c$. We use the length-normalized teacher-forcing log-likelihood
\begin{equation}
  \label{eq:model-likelihood}
  L_{ij} \;=\; \frac{1}{|y_j|}\sum_{t=1}^{|y_j|}
  \log p_\theta\!\left(y_{j,t}\mid y_{j,<t}, x_i, c\right),
\end{equation}
computed without gradients. Length normalization prevents a systematic
preference for shorter responses, while reevaluating $L_{ij}$ as $\theta$
changes allows the matching to adapt to the model's evolving capabilities.

\paragraph{Perturbation-direction consistency.}
The perturbation-direction consistency score is independent of the current
model and captures whether a candidate match reflects the condition-level shift
shared by the response set. We map each top-$k$ sentence to a normalized rank vector
$\mathbf{r}(\cdot)\in[0,1]^{V}$ over the gene vocabulary (rank $0$ is the top
gene; absent genes take the bottom rank $1$). From the pool we compute the mean
displacement
$\bar{\mathbf{d}} = \overline{\mathbf{r}(x)}-\overline{\mathbf{r}(y)}$ and
measure the alignment of each candidate match's displacement with this direction:
\begin{equation}
  \label{eq:direction-consensus}
  D_{ij} \;=\; \cos\!\big(\mathbf{r}(x_i)-\mathbf{r}(y_j),\;\bar{\mathbf{d}}\big).
\end{equation}
This score favors candidate matches that agree with the shared perturbation
direction, even when the observed controls and responses have no cell-level
correspondence.

\paragraph{Composite compatibility score.}
The two scores encode complementary evidence: $L_{ij}$ reflects model
compatibility, whereas $D_{ij}$ reflects perturbation-direction consistency.
Because they have different scales, we standardize each score within the
matching pool. Specifically, for $A\in\{L,D\}$, we compute
\begin{equation}
  \label{eq:score-standardization}
  \hat{A}_{ij}
  \;=\;
  \frac{A_{ij}-\mu_A}{\max(\sigma_A,10^{-6})},
\end{equation}
where $\mu_A$ and $\sigma_A$ are computed across all
$B_{\mathrm{match}}^2$ entries of the corresponding score matrix. We then
combine the standardized scores as
\begin{equation}
  \label{eq:matching-score}
  S_{ij} \;=\; (1-w)\,\hat{L}_{ij} \;+\; w\,\hat{D}_{ij},
\end{equation}
where $w\in[0,1]$ controls the balance between model compatibility and
perturbation-direction consistency. The composite compatibility score rewards
candidate matches that are both plausible to the current generator and
consistent with the observed perturbation shift.

\paragraph{Balanced one-to-one matching.}
We select the matching that maximizes total compatibility subject to a
one-to-one constraint,
\begin{equation}
  \label{eq:balanced-matching}
  \pi^\star \;=\; \arg\max_{\pi}\ \textstyle\sum_i S_{i\,\pi(i)},
\end{equation}
solved with the Hungarian algorithm. Using each response exactly once
preserves target diversity and prevents the supervision from concentrating on a
few easy-to-generate responses. The random pairing created during data
preparation is stored by pool row order and defines the default matching
$\pi_0(i)=i$. At initialization, when the model compatibility score is not yet
informative, the first $10\%$ of sequence-training updates retain $\pi_0$.
For subsequent updates, the confidence gate measures the proposal gain
\begin{equation}
  \label{eq:matching-gain}
  \Delta S
  \;=\;
  \frac{1}{B_{\mathrm{match}}}\sum_{i=1}^{B_{\mathrm{match}}}
  S_{i,\pi^\star(i)}
  -
  \frac{1}{B_{\mathrm{match}}}\sum_{i=1}^{B_{\mathrm{match}}}
  S_{i,\pi_0(i)}.
\end{equation}
We use $j_i=\pi^\star(i)$ when $\Delta S\geq\delta$ and retain
$j_i=\pi_0(i)$ otherwise. The resulting sequence-level objective is
\begin{equation}
\label{eq:sft-objective}
\begin{aligned}
  \mathcal{L}_{\mathrm{SFT}}(\theta)
  ={}&-\frac{1}{B_{\mathrm{match}}}\sum_i
  \frac{1}{|y_{j_i}|}\sum_t \\
  &\log p_\theta\!\left(y_{j_i,t}\mid y_{j_i,<t},x_i,c\right).
\end{aligned}
\end{equation}

\begin{table*}[t]
  \centering
  \caption{Main results on OOD-cell and OOD-pert splits. Ordering (Kendall,
  Pearson) and retrieval (P@50) are reported as percentages. Distributional distances MMD and Wasserstein (Wass) use
  $\downarrow$, meaning lower is better.
  $\mathrm{SFT}_{\mathrm{Dy.}}$ denotes SFT with Dynamic Matching, and
  $\mathrm{GRPO}_{\mathrm{MR}}$ denotes subsequent GRPO with the
  multi-reference reward.}
  \label{tab:main}
  \small
  \setlength{\tabcolsep}{5pt}
  \renewcommand{\arraystretch}{1.04}
  \begin{tabular}{lccccc@{\hskip 20pt}ccccc}
    \toprule
    & \multicolumn{5}{c}{\textbf{OOD-cell}} & \multicolumn{5}{c}{\textbf{OOD-pert}} \\
    \cmidrule(lr){2-6}\cmidrule(lr){7-11}
    Method & Kend. & Pears. & P@50 & MMD~$\downarrow$ & Wass~$\downarrow$
            & Kend. & Pears. & P@50 & MMD~$\downarrow$ & Wass~$\downarrow$ \\
    \midrule
    \rowcolor{gray!15}
    \multicolumn{11}{c}{\textbf{sci-Plex3}} \\
    \addlinespace[1pt]
      CellOT       & 36.02 & 41.06 & 31.97 & 0.035 & 0.123 & --- & --- & --- & --- & --- \\
      scGen        & 36.58 & 41.96 & 33.05 & \textbf{0.021} & \textbf{0.118} & --- & --- & --- & --- & --- \\
      chemCPA      & 36.21 & 41.42 & 32.22 & 0.027 & 0.123 & 37.15 & 42.90 & 34.09 & \textbf{0.030} & 0.123 \\
      PerturbDiff  & 36.11 & 41.03 & 30.79 & 0.033 & 0.120 & 36.82 & 42.13 & 32.18 & 0.035 & \textbf{0.120} \\
      C2S-Scale-2B & 44.74 & 55.43 & \textbf{56.04} & 0.399 & 0.268 & 46.07 & 56.96 & \textbf{57.68} & 0.392 & 0.267 \\
      \addlinespace[2pt]
      Vanilla $\mathrm{SFT}_{\mathrm{Random}}$ & 46.40 & 56.84 & 47.90 & 0.414 & 0.258 & 46.84 & 57.49 & 47.98 & 0.423 & 0.261 \\
      \specialrule{0.35pt}{1pt}{1pt}
      \textbf{PerturbAlign} w/ {\scriptsize $\mathrm{SFT}_{\mathrm{Dy.}}$} & 47.69 & 58.67 & 50.17 & \textbf{0.373} & 0.247 & 48.54 & 59.77 & 51.18 & 0.374 & 0.246 \\
      \rowcolor{gray!8}
      \textbf{PerturbAlign} w/ {\scriptsize $\mathrm{SFT}_{\mathrm{Dy.}}+\mathrm{GRPO}_{\mathrm{MR}}$} & \textbf{58.16} & \textbf{66.01} & 54.33 & 0.341 & \textbf{0.242} & \textbf{58.42} & \textbf{65.97} & 56.01 & \textbf{0.342} & \textbf{0.239} \\
    \midrule
    \rowcolor{gray!15}
    \multicolumn{11}{c}{\textbf{LINCS}} \\
    \addlinespace[1pt]
      CellOT       & 61.37 & 70.37 & 56.49 & 0.557 & 0.265 & --- & --- & --- & --- & --- \\
      scGen        & 70.19 & 80.96 & 71.06 & 0.551 & 0.190 & --- & --- & --- & --- & --- \\
      chemCPA      & 66.11 & 75.95 & 64.18 & 0.553 & 0.225 & 69.36 & 79.71 & 68.98 & 0.267 & \textbf{0.186} \\
      PerturbDiff  & 54.96 & 62.05 & 44.61 & 0.273 & 0.280 & 57.71 & 66.43 & 51.32 & \textbf{0.239} & 0.254 \\
      \addlinespace[2pt]
      Vanilla $\mathrm{SFT}_{\mathrm{Random}}$ & 70.13 & 81.11 & 73.60 & 0.304 & 0.194 & 67.95 & 79.04 & 70.19 & 0.392 & 0.223 \\
      \specialrule{0.35pt}{1pt}{1pt}
      \textbf{PerturbAlign} w/ {\scriptsize $\mathrm{SFT}_{\mathrm{Dy.}}$} & 74.06 & 84.47 & 78.00 & 0.227 & 0.163 & 71.02 & 81.74 & 73.32 & 0.375 & 0.204 \\
      \rowcolor{gray!8}
      \textbf{PerturbAlign} w/ {\scriptsize $\mathrm{SFT}_{\mathrm{Dy.}}+\mathrm{GRPO}_{\mathrm{MR}}$} & \textbf{77.65} & \textbf{87.30} & \textbf{80.51} & \textbf{0.179} & \textbf{0.144} & \textbf{71.77} & \textbf{82.38} & \textbf{73.39} & 0.376 & 0.205 \\
    \bottomrule
  \end{tabular}

  \vspace{3pt}
  \begin{minipage}{0.99\textwidth}
  \footnotesize
  \textit{Notes.} Bold marks the best reported result within each available
  split; for sci-Plex3 distributional distances, we also highlight the best
  cell-sentence result separately. CellOT and scGen cannot evaluate held-out
  perturbations (---). On sci-Plex3, expression-space baselines attain
  substantially lower distributional distances, whereas cell-sentence methods
  are stronger on ordering or retrieval. These metrics capture complementary
  aspects of response quality. Shading marks the complete pipeline.
  \end{minipage}
\end{table*}

\subsection{Multi-reference Reward}
\label{sec:mr}

The same response-set formulation extends naturally to generated responses.
For a prompt $q=(x,c)$, let $\mathcal{R}_{\mathrm{ref}}(q)$ denote the
condition-consistent reference set used to compute the reward, and let
$\{\hat y_i\}_{i=1}^{N}$ be rollouts sampled from the old policy. A generated
response should be judged against these references rather than against an
arbitrary single reference. We therefore average a pairwise ranking score
$\rho$ over the reference set:
\begin{equation}
  \label{eq:multi-reference-reward}
  r_i
  = r(\hat y_i;q)
  = \frac{1}{|\mathcal{R}_{\mathrm{ref}}(q)|}
    \sum_{y\in\mathcal{R}_{\mathrm{ref}}(q)}\rho(\hat y_i,y).
\end{equation}
The resulting multi-reference rewards are standardized within the rollout group,
$A_i=(r_i-\bar r)/(s_r+\epsilon)$, to form group-relative advantages. Let
$u_{i,t}=\pi_\theta(\hat y_{i,t}\mid h_{i,t})/
\pi_{\mathrm{old}}(\hat y_{i,t}\mid h_{i,t})$ be the token-level importance
ratio. We define the clipped surrogate and reference-policy penalty as
\begin{align}
  \ell^{\mathrm{clip}}_{i,t}
  &={\min}\!\left(u_{i,t}A_i,
  {\rm clip}(u_{i,t},1-\varepsilon,1+\varepsilon)A_i\right),
  \label{eq:grpo-clipped-surrogate}\\
  d_{i,t}
  &=D_{\mathrm{KL}}\!\left(\pi_\theta(\cdot\mid h_{i,t})
  \|\pi_{\mathrm{ref}}(\cdot\mid h_{i,t})\right).
  \label{eq:grpo-kl-penalty}
\end{align}
The resulting GRPO objective is
\begin{equation}
  \label{eq:grpo-objective}
  \mathcal{L}_{\mathrm{GRPO}}(\theta)
  =-\frac{1}{N}\sum_i\frac{1}{|\hat y_i|}\sum_t
  \left[\ell^{\mathrm{clip}}_{i,t}-\beta d_{i,t}\right].
\end{equation}
This construction keeps the reward tied to condition-consistent references:
every rollout receives feedback from multiple observed responses instead of
being evaluated against an arbitrarily selected target.

\section{Experiments}

\subsection{Setup}

\paragraph{Datasets.}
We evaluate on sci-Plex3\citep{srivatsan2020massively}, a single-cell chemical screen across cell
lines, doses, and exposure times, and LINCS L1000\citep{subramanian2017next}, a bulk screen over
978 landmark genes spanning chemical and genetic perturbations. Profiles are
represented by their top-200 expressed genes, and perturbations by the
intervention name (with SMILES for drugs), dose, and exposure time. We construct
two condition-level OOD splits. For OOD-cell, a test cell context has not been
observed with its test perturbation, although that context may appear in
training with other perturbations. OOD-pert instead holds out entire
perturbation identities. The remaining conditions form disjoint SFT and GRPO
sets. Evaluation uses eight
control states per sci-Plex3 condition and three per LINCS condition; dataset
sizes are summarized in Table~\ref{tab:splits}.

\paragraph{Model and training.}
We fully fine-tune Qwen3-1.7B-Base \citep{yang2025qwen3}. SFT uses 32K-token
sequences, global batch size 256, and learning rate $2\times10^{-5}$, with
$B_{\mathrm{match}}{=}4$ for sci-Plex3 and $B_{\mathrm{match}}{=}3$ for
LINCS. Dynamic Matching begins after a 10\% random-pairing warmup with
$w{=}0.5$ and $\delta{=}0.02$. GRPO continues from the Dynamic SFT checkpoint
with eight rollouts per prompt and 32 condition-matched references for
sci-Plex3 and 3 for LINCS, Kendall's $\tau_a$ reward, learning rate
$4\times10^{-6}$, temperature 1.0, and KL coefficient $5\times10^{-3}$.

\paragraph{Baselines.}
We compare three groups of methods. We retrain the official implementations of
CellOT, scGen, chemCPA, and PerturbDiff on our
splits; CellOT and scGen do not support unseen perturbations, while on LINCS
chemCPA and PerturbDiff use chemical descriptors when available and identity
fallback otherwise. We evaluate C2S-Scale-2B zero-shot on sci-Plex3. Random-pairing SFT is an identically configured Qwen3
baseline with fixed random targets; it is labeled Vanilla
$\mathrm{SFT}_{\mathrm{Random}}$ in Table~\ref{tab:main} and Vanilla SFT in
Table~\ref{tab:ablation}.

\paragraph{Metrics.}
We evaluate response quality using two groups of metrics:
\begin{itemize}
\setlength{\itemsep}{1pt}
\setlength{\parskip}{0pt}
\setlength{\parsep}{0pt}

\item \textbf{Response-level metrics.}
Kendall's $\tau_a$ and Pearson correlation measure gene ordering, while P@50
measures top-gene retrieval. Kendall and Pearson are mapped to $[0,1]$ and
reported as percentages.

\item \textbf{Distribution-level metrics.}
Maximum mean discrepancy (MMD) and $1$-Wasserstein distance (Wass) compare the
predicted and observed response distributions.

\end{itemize}
Kendall, Pearson, and P@50 are higher-is-better, whereas MMD and Wass are
lower-is-better.

\begin{table}[t]
  \centering
  \caption{Dataset sizes. SFT counts supervised examples,
  GRPO counts training prompts (not online rollouts), and
  OOD-cell/OOD-pert count expanded prediction examples.
  K denotes thousands (e.g., $222$K means $222{,}000$).}
  \label{tab:splits}
  \small
  \setlength{\tabcolsep}{5pt}
  \begin{tabular}{lrrrr}
    \toprule
    Dataset & SFT & GRPO & OOD-cell & OOD-pert \\
    \midrule
    sci-Plex3 & 222K & 1,568 & $1{,}888$ & $1{,}984$ \\
    LINCS     & 536K & 5,610 & $3{,}756$ & $3{,}789$ \\
    \bottomrule
  \end{tabular}
\end{table}

\subsection{Main Results}
\label{sec:main-sft}

Table~\ref{tab:main} reports both datasets and OOD splits with ordering (Kendall
and Pearson), retrieval (P@50), and distributional metrics (MMD and
Wasserstein).

\paragraph{Dynamic SFT improves every reported metric.}
On both datasets and both OOD splits, Dynamic SFT improves over the
identically configured Random-pairing SFT baseline across ordering, retrieval,
and distributional metrics. On sci-Plex3 it gains $+1.3$/$+1.7$ percentage points in
Kendall and $+2.3$/$+3.2$ percentage points in P@50 (OOD-cell / OOD-pert); on
LINCS the gains are larger, $+3.9$/$+3.1$ percentage points in Kendall and
$+4.4$/$+3.1$ percentage points in P@50, with MMD falling by up to $0.077$.
The two models share packing, optimizer, objective, and data, and differ only in
how they select targets during training. The observed gains support adapting
the matches as the model evolves. Their consistency across both OOD splits
further demonstrates transfer beyond the training conditions.

\paragraph{Multi-reference GRPO.}
Multi-reference GRPO continues training from the Dynamic SFT checkpoint and
improves all ordering and retrieval metrics, although the P@50 change on LINCS
OOD-pert is marginal ($+0.07$ percentage points). On
sci-Plex3, Kendall rises from $47.7\%$ to $58.2\%$ on OOD-cell and from
$48.5\%$ to $58.4\%$ on OOD-pert; on LINCS it rises from $74.1\%$ to $77.6\%$
and from $71.0\%$ to $71.8\%$, respectively. The larger sci-Plex3 gains may
partly reflect greater headroom: its Dynamic SFT scores are lower, and its
predictions range over a much larger transcriptomic gene vocabulary. LINCS is
restricted to $978$ landmark genes and already reaches strong SFT performance,
leaving less room for further improvement. GRPO also improves both
distributional distances on LINCS OOD-cell;
on LINCS OOD-pert, the Dynamic SFT checkpoint remains marginally better on these
two population-level metrics. Taken together, the improvements on single-cell
sci-Plex3 and bulk LINCS show that PerturbAlign is effective across distinct
transcriptomic measurement settings.

\paragraph{External baselines.}
PerturbAlign achieves the strongest ordering results across both datasets and
OOD splits, and leads retrieval on LINCS; C2S-Scale remains slightly stronger
on sci-Plex3 retrieval. Expression-space and population-oriented baselines show
complementary strengths. CellOT and scGen attain substantially lower MMD and
Wasserstein on sci-Plex3, while chemCPA and PerturbDiff lead individual
distributional metrics on some other splits, consistent with methods that
directly model continuous profiles or response populations. These distributional
advantages do not uniformly extend to Kendall or P@50, where cell-sentence
methods are often stronger. Thus, the method families exhibit different
strengths, and no single metric fully characterizes response quality.

\begin{table}[t]
  \centering
  \caption{Reward-aggregation ablation on both datasets. Kendall (\%) and MMD
  are reported separately for OOD-cell and OOD-pert. The $\uparrow$ marker means
  higher is better, whereas $\downarrow$ means lower is better. Single-Ref uses
  one fixed reference per prompt; the multi-reference variants differ only in
  score aggregation.}
  \label{tab:reward-ablation}
  \small
  \setlength{\tabcolsep}{5pt}
  \begin{tabular}{lcccc}
    \toprule
    \multirow{2}{*}{Aggregation}
      & \multicolumn{2}{c}{OOD-cell}
      & \multicolumn{2}{c}{OOD-pert} \\
    \cmidrule(lr){2-3}
    \cmidrule(lr){4-5}
      & Kendall $\uparrow$
      & MMD $\downarrow$
      & Kendall $\uparrow$
      & MMD $\downarrow$ \\
    \midrule

    \rowcolor{gray!15}
    \multicolumn{5}{c}{\textbf{sci-Plex3}} \\

    Single-Ref
      & 55.86 & 0.357
      & 56.22 & 0.358 \\
    Multi-Ref-Max
      & 54.34 & \textbf{0.337}
      & 54.95 & 0.344 \\
    Multi-Ref-Avg
      & \textbf{58.16} & 0.341
      & \textbf{58.42} & \textbf{0.342} \\

    \midrule

    \rowcolor{gray!15}
    \multicolumn{5}{c}{\textbf{LINCS}} \\

    Single-Ref
      & 76.44 & 0.193
      & 71.51 & 0.393 \\
    Multi-Ref-Max
      & 77.53 & 0.180
      & \textbf{71.78} & 0.389 \\
    Multi-Ref-Avg
      & \textbf{77.65} & \textbf{0.179}
      & 71.77 & \textbf{0.376} \\

    \bottomrule
  \end{tabular}
\end{table}

\subsection{Ablation Studies}
\label{sec:ablation}

\subsubsection{Reward Aggregation}
\label{sec:reward-ablation}

We isolate how reference choice affects the scalar GRPO reward by comparing a
fixed response reference (Single-Ref) with multi-reference rewards reduced by
either maximum or average aggregation. All variants start from the same Dynamic
SFT checkpoint and share the rollout budget, three-epoch schedule, and
per-reference score $\rho$; they differ only in which condition-consistent
references enter the reward and how their scores are reduced.
Table~\ref{tab:reward-ablation} reports Kendall
and MMD separately on OOD-cell and OOD-pert, without combining the two regimes.

Multi-Ref-Avg improves over Single-Ref on both metrics in all four evaluations.
Kendall increases by $2.30$/$2.20$ percentage points on sci-Plex3 and
$1.21$/$0.26$ percentage points on LINCS (OOD-cell/OOD-pert), while MMD decreases by
$0.016$/$0.016$ and $0.014$/$0.017$, respectively. Multi-Ref-Max is less
consistent: although it reduces MMD relative to Single-Ref in all four
evaluations, it lowers Kendall by $1.52$/$1.27$ percentage points on sci-Plex3
OOD-cell/OOD-pert. Across the tested aggregation rules, averaging obtains the
highest Kendall in three of four evaluations and the lowest MMD in three of
four. Maximum aggregation retains isolated advantages---the lowest sci-Plex3
OOD-cell MMD and a $0.01$-percentage-point Kendall edge on LINCS OOD-pert---but
does not improve every metric over Single-Ref. These results show that using
multiple references is not sufficient by itself: how their scores are
aggregated materially affects the trade-off between gene ordering and
distributional fidelity. In our experiments, averaging provides the more
consistent aggregation rule; on sci-Plex3, maximum aggregation instead improves
distributional proximity at the expense of ordering quality.

\subsubsection{Dynamic Matching}

We isolate the scoring signals and confidence gate of Dynamic Matching on a
sci-Plex3
development subset ($14K$ training rows; $928$ held-out development rows),
while holding the model, data, packing, and cross-entropy objective fixed
(Table~\ref{tab:ablation}). All variants use
$B_{\mathrm{match}}{=}4$. We denote the likelihood score by $L$ and the
direction-consistency score by $D$.

\begin{table}[t]
  \centering
  \caption{Component ablation of Dynamic Matching on the sci-Plex3 development
  subset. $L$ and $D$ denote the likelihood and
  direction-consistency scores. $\Delta$K is the percentage-point change from
  Vanilla SFT under the same packing configuration. Kendall (\%) and MMD/Wass
  are marked with $\uparrow$ for higher-is-better and $\downarrow$ for
  lower-is-better, respectively.}
  \label{tab:ablation}
  \small
  \setlength{\tabcolsep}{2pt}
  \begin{tabular}{lcccc}
    \toprule
    Variant & Kend. & $\Delta$K & MMD~$\downarrow$ & Wass~$\downarrow$ \\
    \midrule
    Vanilla SFT                       & 43.54 & $+0.00$ & 0.346 & 0.194 \\
    Random permutation               & 43.73 & $+0.19$ & 0.372 & 0.202 \\
    \midrule
    PerturbAlign w/ $L$                & 44.87 & $+1.34$ & 0.316 & 0.190 \\
    PerturbAlign w/ $D$                & 44.32 & $+0.78$ & 0.301 & 0.186 \\
    PerturbAlign w/ $L{+}D$            & 46.36 & $+2.82$ & 0.284 & 0.182 \\
    \textbf{PerturbAlign w/ $L{+}D$ + gate} & \textbf{47.14} & \textbf{+3.60} & \textbf{0.271} & \textbf{0.179} \\
    \bottomrule
  \end{tabular}
\end{table}

\paragraph{Score components.}
Random permutation yields a Kendall gain of only $0.19$ percentage points and worsens both
distributional distances, showing that changing pairings without an informative
score is insufficient. Under the same Hungarian matching procedure, likelihood
$L$ improves Kendall by $1.34$ percentage points over Random-pairing SFT and reduces
MMD/Wasserstein
from $0.346/0.194$ to $0.316/0.190$. Direction consistency $D$ yields a smaller
Kendall gain of $0.78$ percentage points but lower distributional distances of
$0.301/0.186$. Thus, the two individual signals favor different aspects of
response quality: $L$ better preserves gene ordering, whereas $D$ better matches
the response distribution. Combining $L$ and $D$ gives the best ungated result
on every metric, with a $2.82$-percentage-point Kendall gain and distances of
$0.284/0.182$. This joint improvement supports the complementarity of model
compatibility and data-derived perturbation direction.

\paragraph{Confidence gate.}
Adding the gate to the combined score raises Kendall from $46.36\%$ to $47.14\%$
and further reduces MMD from $0.284$ to $0.271$ and Wasserstein from $0.182$ to
$0.179$, corresponding to an additional $0.78$ percentage points in Kendall
and reductions of $0.013/0.003$ in the two distances. Without the gate, every
pool accepts the Hungarian proposal, whereas the gate retains the default
matching unless the score gain reaches $\delta$. Relative to Random-pairing
SFT, the complete configuration improves Kendall by $3.60$ percentage points
and reduces MMD and Wasserstein by $0.075$ and $0.015$. The consistent
improvement over the ungated $L{+}D$ variant supports confidence gating as an
additional refinement of the combined scoring rule.

\section{Analysis}
\label{sec:analysis}

\begin{figure}[t]
  \centering
  \includegraphics[width=\columnwidth]{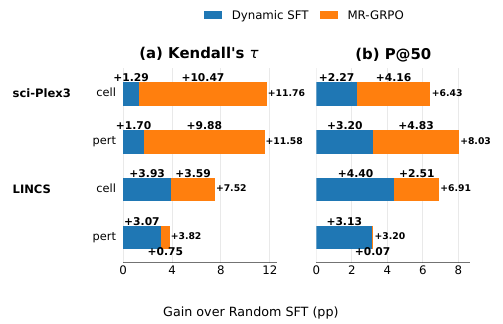}
  \caption{\textbf{Observed performance progression across learning stages.}
  Gains over Random-pairing SFT in Kendall and P@50. Blue compares Dynamic SFT
  with Random-pairing SFT; orange is the further gain after multi-reference
  GRPO, including policy optimization.}
  \label{fig:stage-progression}
\end{figure}

\paragraph{Stagewise Learning Progression.}
Figure~\ref{fig:stage-progression} traces the observed training progression.
Dynamic SFT raises Kendall by $1.29/1.70$ percentage points on sci-Plex3 and
$3.93/3.07$ percentage points on LINCS (OOD-cell/OOD-pert); GRPO adds
$10.47/9.88$ percentage points on sci-Plex3 and $3.59/0.75$ percentage points
on LINCS.
The larger sci-Plex3 increment may partly reflect greater headroom, given its
lower pre-GRPO scores, whereas LINCS starts from a stronger checkpoint over a
smaller landmark-gene space. Table~\ref{tab:reward-ablation} provides the
controlled attribution of reward aggregation.

\paragraph{Dynamic Matching Across OOD Regimes.}

\begin{figure}[t]
  \centering
  \includegraphics[width=\columnwidth]{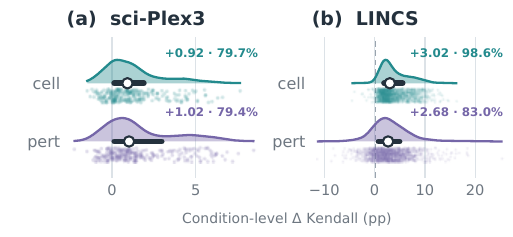}
  \caption{\textbf{Condition-level gains of Dynamic Matching.}
  Distributions of Kendall gains from Dynamic SFT over Random-pairing SFT
  across conditions. Labels report median gains and percentages of improved
  conditions.}
  \label{fig:ood-condition-gains}
\end{figure}

The confidence gate accepts revised matches for $90.9\%$ of sci-Plex3
pools and $78.5\%$ of LINCS pools; the remainder retain the default matching
when the candidate gain falls below the threshold. Thus, matching remains
active while filtering weak proposals.
Dynamic SFT improves Kendall for $79.7\%/79.4\%$ of sci-Plex3 conditions and
$98.6\%/83.0\%$ of LINCS conditions on OOD-cell/OOD-pert
(Figure~\ref{fig:ood-condition-gains}). Median gains are $0.92/1.02$ and
$3.02/2.68$ percentage points, respectively. The broader LINCS OOD-pert distribution has
a negative tail but retains a positive median and an $83.0\%$ condition win
rate.

\paragraph{Control-State Robustness}

\begin{figure}[t]
  \centering
  \includegraphics[width=\columnwidth]{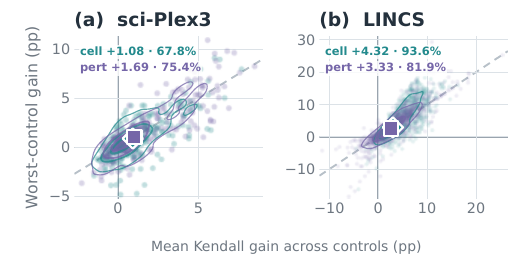}
  \caption{\textbf{Robustness across control states.}
  Gains from Dynamic SFT over Random-pairing SFT in mean and worst-control
  Kendall. Labels report mean worst-control gains and percentages of improved
  conditions.}
  \label{fig:control-state}
\end{figure}

Varying the input control while fixing the intervention, Dynamic SFT raises
mean worst-control Kendall by $1.08/1.69$ percentage points on sci-Plex3 and
$4.32/3.33$ percentage points on LINCS (OOD-cell/OOD-pert). Worst-control scores improve for
$67.8\%/75.4\%$ and $93.6\%/81.9\%$ of conditions, respectively. Mean and
worst-control gains are strongly associated ($\rho=0.70/0.81$ and
$0.79/0.88$), so the aggregate advantage extends to lower-performing controls
(Figure~\ref{fig:control-state}).

Generated responses retain input specificity: their top-$50$ overlap with the
supplied control exceeds overlap with alternative controls in every evaluation.
This matched-control advantage reaches $2.68/2.78$ percentage points on sci-Plex3
and $10.47/4.14$ percentage points on LINCS, supporting input-conditioned robustness while retaining
the selected match as a training-time target rather than an observed
cell-level correspondence.

\section{Related Work}
\paragraph{LLMs for cellular modeling.}
Earlier single-cell foundation models, including Geneformer, scGPT,
scFoundation, and GeneCompass, pretrain on large expression atlases to learn
transferable cellular representations
\citep{theodoris2023transfer,cui2023scgpt,hao2023large,
yang2024genecompass}. LLMs instead expose cells through text or
gene-sequence interfaces: ChatCell \citep{fang2024chatcell} supports
conversational analysis, while Cell2Sentence \citep{levine2024cell2sentence}
and C2S-Scale \citep{rizvi2025scaling} serialize highly expressed genes for
annotation and conditional perturbation generation. Subsequent work introduces
reasoning traces, retrieval, or verifiable rewards, including CellReasoner
\citep{cao2025cellreasoner}, Cell-o1 \citep{fang2025cell}, PerturbQA
\citep{wu2025contextualizing}, SynthPert \citep{phillips2025synthpert}, and
CellDuality \citep{chen2026cellduality}. In parallel, CellVerse
\citep{zhang2026cellverse} and SC-Arena \citep{zhao2026sc} broaden evaluation
from isolated annotation to multi-omic reasoning and unified cell generation
and prediction.
Together, these works establish LLMs as a general interface for cellular
modeling, but their training still requires concrete input--target records.

\paragraph{Perturbation learning from independently sampled cells.}
Perturbation screens observe independent control and response populations, not
paired cellular counterfactuals. Methods such as scGen, CPA, and GEARS learn
latent shifts, compositional effects, or profile-level predictors from these
data. Population-aware approaches instead model the marginals explicitly:
CellOT, W1OT, and CMonge learn transport maps
\citep{chen2024fast,driessen2026conditional}; Doloris and scDFM use diffusion or flow
matching \citep{chi2025doloris,yu2026scdfm}; and PerturbDiff and SCALE operate
directly on response distributions
\citep{yuan2026perturbdiff,chen2026scale}. PerturbAlign addresses the same
missing-correspondence problem for LLM training by constructing adaptive SFT
targets and set-based rewards without treating selected pairs as observed
cell-level correspondences.

\section{Conclusion}

Cell perturbation data provide independently observed control and response sets
without cell-level correspondence. We formulate this challenge for LLM-based
gene-sequence generation as learning from condition-consistent response sets
and introduce PerturbAlign to preserve this multi-reference supervision.
Dynamic Matching constructs adaptive targets for SFT, while the multi-reference
reward evaluates GRPO outputs against multiple observed responses.
Across sci-Plex3 and LINCS under OOD-cell and OOD-pert splits,
PerturbAlign improves Kendall correlation by $8.7$ percentage points and reduces
MMD by $0.074$ on average relative to Random-pairing SFT. Ablations and
control-state analyses further support the effectiveness and robustness of the
proposed components. More broadly, our results suggest that autoregressive
models trained on unpaired biological data should retain the observed response
set rather than treat arbitrary fixed matches as ground-truth supervision.

% Do not include acknowledgments in the anonymous submission.

\bibliography{references}

\end{document}